%% file: main.tex
\PassOptionsToPackage{table}{xcolor}
\documentclass[sigconf,9pt]{acmart}
\AtBeginDocument{%
  \providecommand\BibTeX{{%
    \normalfont B\kern-0.5em{\scshape i\kern-0.25em b}\kern-0.8em\TeX}}}

\copyrightyear{2027}
\acmYear{2027}
\usepackage{acmart-cc-compat}
\setcopyright{cc}
\setcctype{by}
\acmConference[SenSys '27]{ACM/IEEE International Conference on Embedded Artificial Intelligence and Sensing Systems}{May 17-20, 2027}{Boulder, CO, USA}
\acmBooktitle{ACM/IEEE International Conference on Embedded Artificial Intelligence and Sensing Systems (SenSys '27), May 17-20, 2027, Boulder, CO, USA}
\acmDOI{10.1145/3862575.3862807}
\acmISBN{979-8-4007-3124-2/2027/05}

\usepackage[ruled,linesnumbered]{algorithm2e}
\usepackage{subfigure}
\usepackage{multicol}
\usepackage{algorithmic}
\usepackage{caption}
\makeatletter
\renewcommand\section{\@startsection{section}{1}{\z@}%
  {-.55\baselineskip}%
  {.18\baselineskip}%
  {\ACM@NRadjust\@secfont}}
\renewcommand\subsection{\@startsection{subsection}{2}{\z@}%
  {-.45\baselineskip}%
  {.15\baselineskip}%
  {\ACM@NRadjust\@subsecfont}}
\renewcommand\subsubsection{\@startsection{subsubsection}{3}{\z@}%
  {-.35\baselineskip}%
  {-3.5\p@}%
  {\ACM@NRadjust{\@subsubsecfont\@adddotafter}}}
\makeatother
\usepackage{bbding}
\usepackage{pifont}
\usepackage{graphicx} %
\usepackage{url}
\usepackage{gensymb}

\usepackage{booktabs}   %
\usepackage{makecell}   %
\usepackage{colortbl}      %
\usepackage{booktabs}      %

\usepackage{amssymb}       %

\ifodd 1
\newcommand{\rev}[1]{#1} %
\newcommand{\com}[1]{\textbf{\color{red}(COMMENT: #1)}} %
\else
\newcommand{\rev}[1]{#1}
\newcommand{\com}[1]{}
\fi

\newcommand{\newcite}[1]{\cite{#1}}

\begin{document}

\title[When RGB goes blind: Robust Depth Estimation via Event-LiDAR Fusion]
{\texorpdfstring{When RGB goes blind: Robust Depth Estimation via\\ Event-LiDAR Fusion}{When RGB goes blind: Robust Depth Estimation via Event-LiDAR Fusion}}

\author{%
Wenhua Ding\textsuperscript{1,*},
Chi Liu\textsuperscript{1,*},
Shihan Peng\textsuperscript{1},
Haoyang Wang\textsuperscript{1},
Shilong Ji\textsuperscript{1},
Zhengli Zhang\textsuperscript{1},
\\[-1pt]
Yude Li\textsuperscript{2},
Changqing Guo\textsuperscript{1},
Jingao Xu\textsuperscript{3},
Yunhao Liu\textsuperscript{1},
Xinlei Chen\textsuperscript{1,\(\dagger\)}%
}
\affiliation{%
  \institution{\textsuperscript{1}Tsinghua University, China;
  \textsuperscript{2}Harbin Institute of Technology, China;
  \textsuperscript{3}The University of Hong Kong, China}
  \country{}
}
\edef\tsinghuaemails{\string{dingwh24,liuchi25,psh26,haoyang-22,jsl25,zhangzl24,gcq24\string}@mails.tsinghua.edu.cn}
\expandafter\email\expandafter{\tsinghuaemails}
\email{24s053054@stu.hit.edu.cn, jingaoxu@hku.hk, yunhao@tsinghua.edu.cn, chen.xinlei@sz.tsinghua.edu.cn}

\renewcommand{\shortauthors}{Ding et al.}
\renewcommand{\authors}{Wenhua Ding\and Chi Liu\and Shihan Peng\and
  Haoyang Wang\and Shilong Ji\and Zhengli Zhang\and Yude Li\and
  Changqing Guo\and Jingao Xu\and Yunhao Liu\and Xinlei Chen}

\begin{abstract}

\looseness=-1
\rev{RGB-LiDAR systems estimate dense metric depth by combining image structure with sparse range, but their structural guidance degrades under low light, motion blur, and saturation. Event cameras retain high-temporal-resolution contours and motion boundaries in these conditions, yet Event-LiDAR estimation remains under-constrained because both modalities are sparse. We present ELF-Net, whose primary contribution is a training-time framework that transfers dense geometric knowledge from an RGB depth foundation model into an Event-LiDAR student; inference uses only events and sparse LiDAR. The transfer is realized through scan-pattern Pseudo-LiDAR pretraining and scale-invariant structural guidance grounded by real LiDAR. On our held-out DSEC split, ELF-Net performs best among the evaluated methods, achieving 0.71 overall and 0.80 nighttime disparity MAE. In the three self-collected real-world scenes shown in Fig.~\ref{fig:comp}, ELF-Net achieves disparity MAEs of 0.55, 0.65, and 1.08~px under normal light, low light, and high-speed motion, respectively. Stage-wise profiling on a desktop RTX~5090 yields a summed neural-path latency of 52.43~ms (19.07~FPS-equivalent) at $640\times480$.}

\end{abstract}


\makeatletter
\g@addto@macro\@authornotes{%
\begingroup
\renewcommand{\thefootnote}{}
\footnotetext{\textsuperscript{*}Equal contribution; \textsuperscript{\(\dagger\)}Corresponding author.}
\endgroup}
\patchcmd{\@mkbibcitation}{\@formatdoi{\@acmDOI}}{\mbox{\@formatdoi{\@acmDOI}}}{}{}
\makeatother
\maketitle

\input{intro_SenSys25}
\input{backgroundandmotivation}
\input{Overview}
\input{Design}
\input{loss}
\input{implementation}
\input{Evaluation}
\input{Discussion}
\input{relatedWork}
\input{Conclusion}

\begin{acks}
This work was supported by the National Natural Science Foundation of China under Grant~\mbox{62371269}, the Shenzhen Low-Altitude Airspace Strategic Program Portfolio under Grant~\mbox{Z25306110}, the Shenzhen Science and Technology Program under Grant~\mbox{ZDCYKCX20250901094203005}, and the Tsinghua University--Toyota Motor Corporation Joint Research Center for AI Technology of Automated Vehicle.
\end{acks}

\bibliographystyle{ACM-Reference-Format}
\bibliography{reference}

\end{document}

%% file: intro_SenSys25.tex
\newcommand{\no}{\textcolor{red}{\ding{55}}}
\newcommand{\yes}{\textcolor{green!70!black}{\ding{51}}}

\section{Introduction}

\looseness=-1
\rev{Low-altitude autonomy spans delivery and city-scale sensing~\newcite{chen2022deliversense,chen2024ddl}, disaster response~\cite{wan2022accurate}, multi-UAV wildfire coordination~\newcite{chen2024soscheduler}, and aerial data collection for wildfire spread forecasting~\newcite{zhou2026firesentry}. Collaborative SLAM~\cite{xu2022swarmmap} and the TransformLoc line of work on heterogeneous-swarm localization~\newcite{wang2024transformloc,wang2026aerialshepherds} illustrate the demand for reliable geometry. Dense metric depth supports navigation and reconstruction, and event sensing has enabled fast drone obstacle avoidance~\cite{xu2023taming}. High-rate drone positioning has also benefited from event-enhanced visual positioning~\newcite{wang2026ev} and event--radar fusion~\newcite{wang2025ultra}. Depth-completion systems often use sparse LiDAR for metric samples and RGB appearance to guide depth across unmeasured pixels~\cite{ma2018sparse,tang2024bilateral}. Their accuracy depends on \mbox{the structural quality of the RGB frame.}}

\rev{Motion blur and poor illumination degrade frame-based perception~\cite{guo2020watch,rashed2019fusemodnet}. In approaches such as BP-Net, RGB intensity differences and spatial distances guide propagation, so unreliable RGB edges can blur depth boundaries~\cite{tang2024bilateral}.} Event cameras capture brightness changes asynchronously, helping preserve edges and motion boundaries where frame imagery degrades~\cite{gallego2020event,posch2010qvga}. \rev{Recent work uses event vision for mobile perception~\newcite{wang2026eventcamera}, including high-frequency vehicle perception~\cite{xia2026eventeye}, contactless sensing of propellers and drone dynamics~\newcite{chen2026eventpro}, and event-anchored image--LiDAR fusion for optical and scene flow~\newcite{guo2026x2fusion}. These properties motivate using events to guide \mbox{depth estimation when RGB is unreliable.}}

\begin{figure*}[t]
    \centering
    \includegraphics[width=0.96\textwidth]{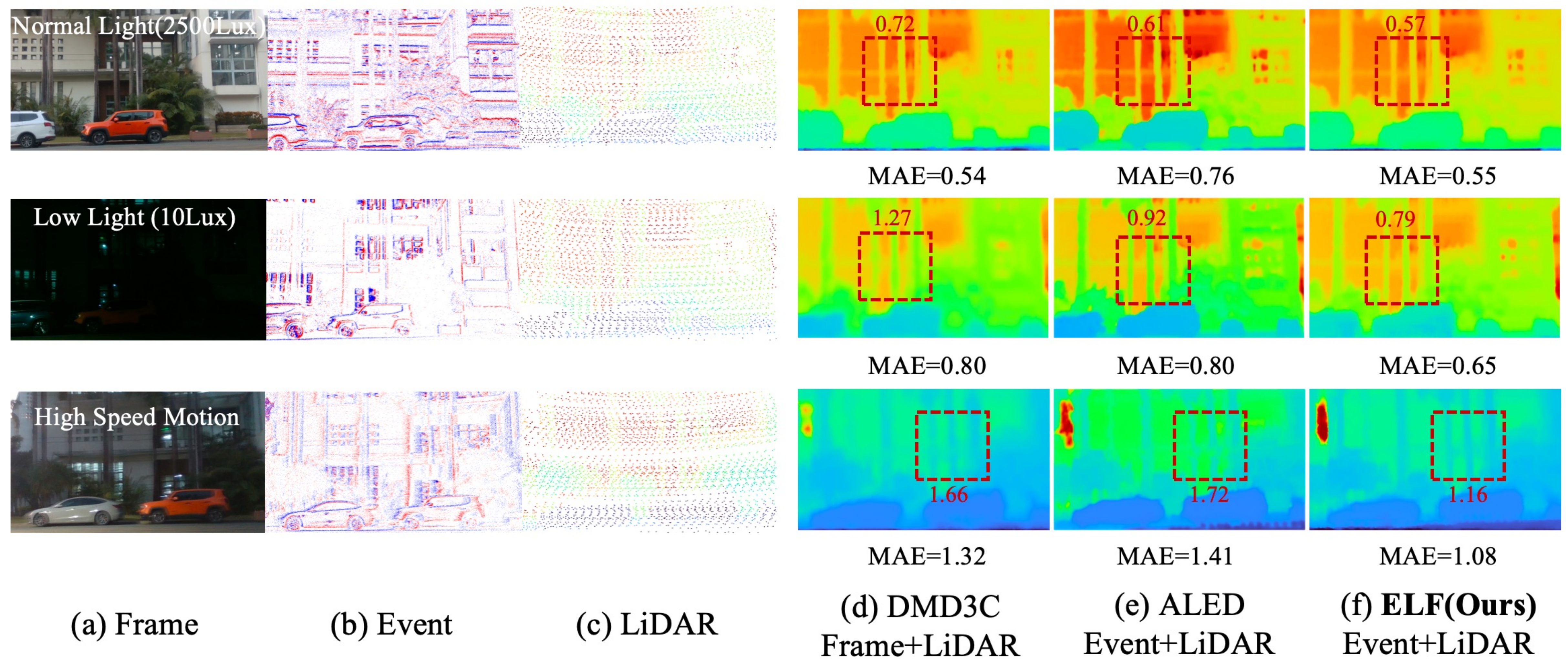}
    \vspace{0.05cm}
    \caption{\rev{Quantitative real-world comparison on our self-collected Event-LiDAR data.}
    \textnormal{
    \rev{Rows evaluate normal light (2500~lux), low light (10~lux), and high-speed motion.}
    (a)-(c) Sensor inputs. (d) DMD3C [RGB+LiDAR] baseline. (e) ALED [Event+LiDAR] baseline. (f) \textbf{ELF-Net (Ours)}.
    \rev{Values below the predictions report disparity MAE (px) over valid reference pixels; red values cover the marked challenging regions. \mbox{ELF-Net yields image-level MAEs of 0.55, 0.65, and 1.08~px and region MAEs of 0.57, 0.79, and 1.16~px across the three conditions.}}
    }}
    \Description{Three rows compare RGB, event, and sparse LiDAR inputs with depth predictions from DMD3C, ALED, and ELF-Net under normal light, low light, and fast motion. Annotations report image-level and regional disparity MAE in pixels.}
    \label{fig:comp}
    \vspace{-0.12cm}
\end{figure*}

However, using events as the structural carrier does not by itself solve dense depth estimation. Event streams retain contours and motion boundaries, but each event only marks a sparse brightness change; it does not carry dense appearance, semantic texture, or physical range. Sparse LiDAR supplies metric depth, yet only at projected scan locations. The fusion problem is therefore still under-constrained: events suggest where depth propagation should respect structure, while LiDAR anchors only a few distances. A model must learn how sparse measurements extend across surfaces and stop at depth discontinuities, which requires dense geometric knowledge beyond raw Event-LiDAR observations. \rev{ELF-Net addresses this gap by transferring RGB-foundation geometry into an Event-LiDAR student during training. Its novelty lies in this dense-geometry transfer rather than in the Event-LiDAR sensing configuration itself, which has been explored by ALED~\cite{Brebion2023LearningTE} and DELTA~\cite{Brebion2025DELTADD}. Figure~\ref{fig:comp} presents scene-level quantitative comparisons on \mbox{data collected with our physical platform}.}

Large-scale visual pretraining can produce dense features for downstream perception~\cite{simeoni2025dinov3}. In ELF-Net, Depth Anything V2 provides a dense depth target from RGB during training~\cite{yang2024depth}. Its predictions describe surface continuity, object boundaries, and scene layout across image regions with few event or LiDAR measurements.

\noindent \textbf{Our Work.} We propose \textbf{ELF-Net}, an Event-LiDAR depth estimation framework that \rev{transfers dense VFM geometry to a student during training}. During inference, it removes RGB, the foundation model, and the Pseudo-LiDAR generator, relying only on events for structural cues and sparse LiDAR for metric anchoring.

The key system challenge is how to embed this VFM knowledge into the Event-LiDAR pipeline without carrying RGB or the foundation model into \rev{inference}. \rev{Using established Time-Surface and E-RAFT representations as event inputs, ELF-Net realizes the transfer in two stages: (i) scan-pattern Pseudo-LiDAR pretraining exposes the student to sparse inputs paired with dense foundation targets, and (ii) structure-guided metric adaptation transfers scale-invariant local geometry while \mbox{real sparse LiDAR preserves metric scale}.}

In summary, this paper makes the following contributions.

\noindent $\bullet$ \rev{We introduce a training-time transfer framework that moves dense RGB-foundation geometry into an Event-LiDAR student while using \mbox{events and sparse LiDAR at inference}.}

\noindent $\bullet$ \rev{We realize the transfer through two stages: scan-pattern Pseudo-LiDAR pretraining followed by structure-guided \mbox{metric adaptation with real sparse LiDAR}.}

\noindent $\bullet$ \rev{We evaluate ELF-Net on a held-out DSEC split and self-collected UAV/UGV data. It achieves 0.71 overall and 0.80 nighttime disparity MAE on DSEC, and 0.55, 0.65, and 1.08~px in the three self-collected scenes (Fig.~\ref{fig:comp}), spanning \mbox{normal light, low light, and high-speed motion}.}

\begin{figure}[t]
    \centering
        \includegraphics[width=1.0\columnwidth]{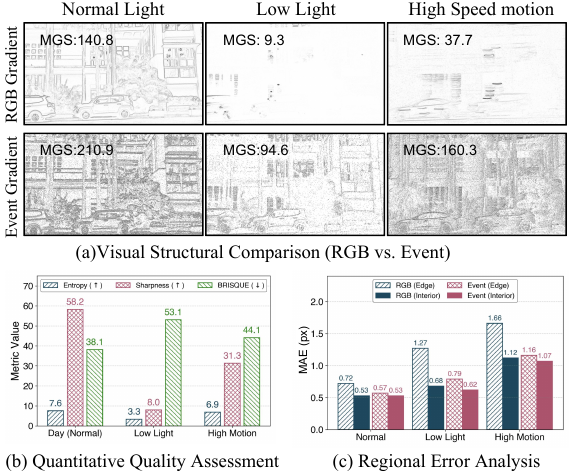}
        \vspace{0.02cm}
    \caption{\rev{Structural cues from RGB frames and event streams.}
    \textnormal{\rev{(a) Representative inputs and Mean Gradient Score (MGS). (b) Image-quality metrics under adverse conditions. (c) Regional disparity MAE (px) for RGB--LiDAR (DMD3C) and Event--LiDAR (ELF-Net), \mbox{separated into edge and interior regions.}}}}
    \Description{RGB and event gradients under normal light, low light, and fast motion, with image-quality metrics and regional disparity MAE in pixels for DMD3C and ELF-Net.}
    \label{fig:motivation_overall}
    \vspace{-0.08cm}
\end{figure}

\begin{figure*}[t]
    \centering
    \includegraphics[width=0.98\textwidth]{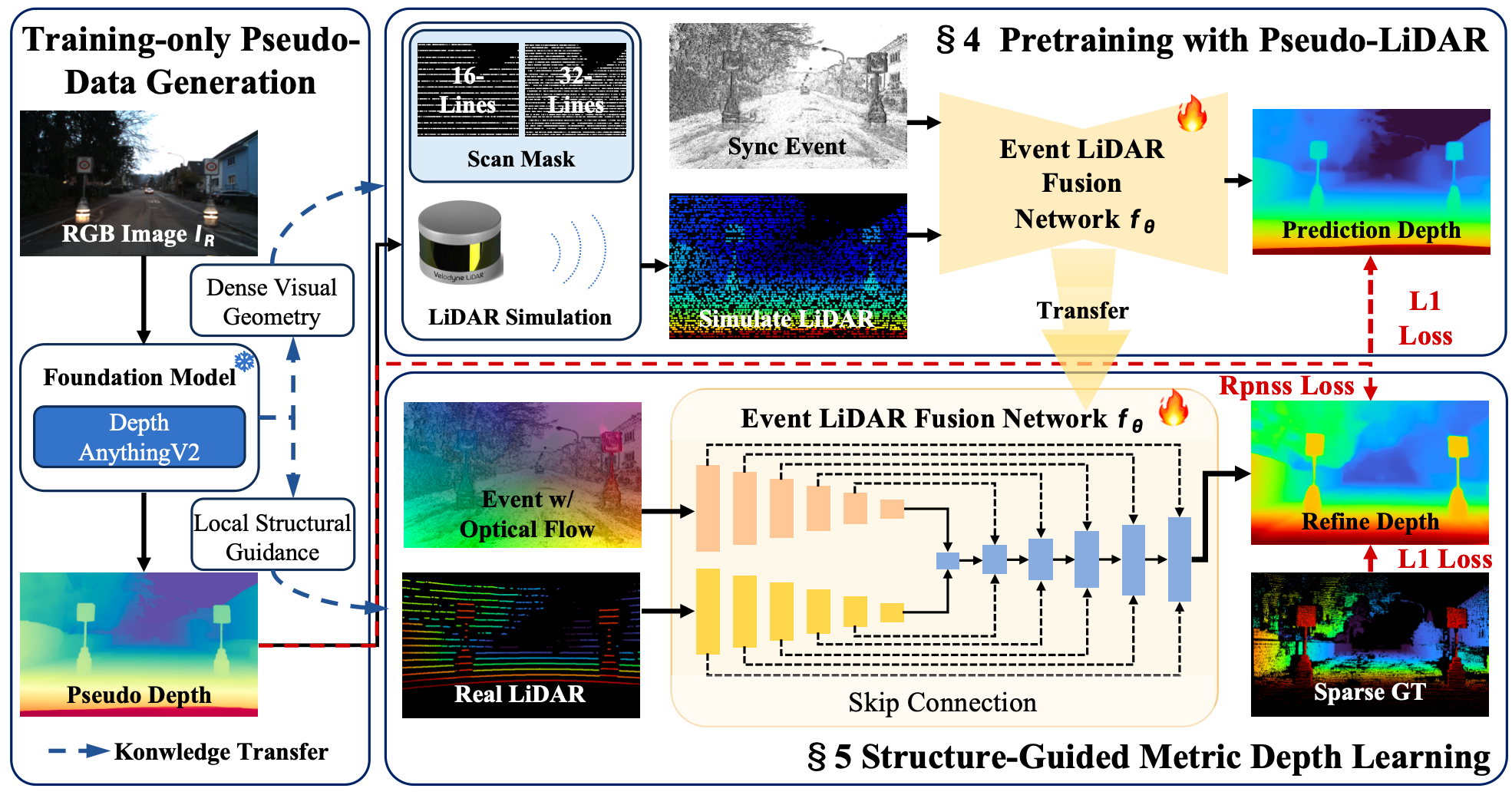}
    \caption{\rev{Two-stage foundation-geometry transfer in ELF-Net.}
    \textnormal{\rev{During Pseudo-LiDAR pretraining, a frozen depth foundation model generates dense pseudo depth from RGB and scan masks produce sparse student inputs. During metric adaptation, locally normalized foundation depth supplies structural guidance and real sparse LiDAR supplies metric supervision. RGB and the foundation model are used only during training. ``Real LiDAR'' denotes the sparse student input, \mbox{whereas ``Sparse GT'' denotes valid reference pixels used only by the metric loss.}}}}
    \Description{A two-stage training diagram showing Pseudo-LiDAR pretraining with a depth foundation model and structure-guided metric depth learning with sparse LiDAR.}
    \label{fig:two_stage_training_pipeline}
    \vspace{-0.08cm}
\end{figure*}

%% file: backgroundandmotivation.tex
\section{Background and Motivation}
\subsection{\texorpdfstring{\rev{Structural Guidance for Sparse \mbox{Depth Completion}}}{Structural Guidance for Sparse Depth Completion}}

Reconstructing dense metric depth from sparse LiDAR is a fundamental challenge in 3D perception. In standard fusion pipelines, sparse LiDAR provides absolute scale anchors, while RGB imagery supplies structural guidance. These methods assume that photometric edges, such as object boundaries~\cite{khan2022comprehensive}, correspond to geometric depth discontinuities. Leading propagation networks therefore rely on image gradients to propagate depth between sparse LiDAR points and unmeasured pixels.

\subsection{Degradation of RGB Cameras}
However, this assumption breaks down in extreme scenarios because frame cameras suffer from limited dynamic range and low temporal resolution under motion~\cite{bardow2016simultaneous}.

\rev{The difference follows from sensing physics. An RGB pixel integrates irradiance over an exposure: a longer exposure collects more photons but averages motion, whereas a shorter one reduces blur but risks underexposure; saturation clips intensity. Let $L=\log I$. An event triggers when $p_k[L(x_k,y_k,t_k)-L(x_k,y_k,t_k^-)]\geq C$, where $p_k\in\{-1,+1\}$ is the polarity, $C>0$ is the contrast threshold, and $t_k^-$ is that pixel's preceding reference time~\cite{gallego2020event,posch2010qvga}. This avoids fixed-exposure integration but still requires temporal contrast and remains sensitive to flicker and noise.}

We analyze RGB and LiDAR failure modes in Fig.~\ref{fig:motivation_overall}. The primary bottleneck is a coupled degradation of structural edges and overall image quality under adverse sensing conditions.

\noindent \textbf{Degradation in Low Light:} \rev{In low-light environments ($<10$~lux), the signal-to-noise ratio (SNR) of RGB sensors decreases sharply.} As visualized in Fig.~\ref{fig:motivation_overall}(a), the \textit{Mean Gradient Score (MGS)} of RGB frames collapses from 140.8 in normal light to 9.3. This indicates that structural edges, the critical signals for depth guidance, are largely lost to underexposure and sensor noise.

\noindent \textbf{Degradation in Fast Motion:} \rev{Fast maneuvers induce blur that erodes high-frequency detail.} As shown in Fig.~\ref{fig:motivation_overall}(b), the \textit{Sharpness} score drops to 31.3. The image becomes structurally weak, with MGS falling to 37.7 (Fig.~\ref{fig:motivation_overall}(a)), weakening object boundaries.

\noindent \textbf{Consequences:} Without reliable structural guidance, traditional methods fail to delineate boundaries and suffer from depth bleeding. \rev{In Fig.~\ref{fig:comp}, DMD3C reaches 1.66~px regional disparity MAE under fast motion, whereas ELF-Net better preserves \mbox{boundary detail in the same region.}}

\subsection{Event Camera: Robust Edge Extraction}
Event cameras asynchronously measure \rev{pixel-wise} logarithmic brightness changes~\cite{gallego2020event}. High dynamic range helps preserve temporal contrast under challenging illumination, and raw events encode changes in brightness without directly measuring absolute intensity or physical range~\cite{posch2010qvga,rebecq2019high}.

\noindent \textbf{Consistent Edge Preservation:} \rev{In Fig.~\ref{fig:motivation_overall}(a), event MGS remains above 94 while RGB MGS falls to 9.3. Under high-speed motion (Fig.~\ref{fig:comp}), ELF-Net reduces regional disparity MAE from 1.66~px for DMD3C to 1.16~px. These measurements motivate event-based structural guidance; broader distribution-level \mbox{behavior is evaluated on DSEC in \S\ref{sec:robustness_evaluation}}.}

\rev{These observations suggest a concrete design direction: ELF-Net retains LiDAR as the metric anchor and uses high-temporal-resolution event cues as the online structural carrier.}

\rev{Vision foundation models provide the complementary training signal. Their dense predictions encode contour-to-surface relationships and scene layout, but their RGB input remains unsuitable as the sole online structural source under the conditions that motivate event sensing. ELF-Net therefore uses foundation depth as a training-time geometric reference, events as the online structural carrier, and LiDAR as the metric anchor.}

\noindent \textbf{\rev{Two-stage geometry transfer.}}
\rev{ELF-Net first pairs scan-pattern Pseudo-LiDAR with dense foundation targets to learn sparse-to-dense propagation, then adapts the student with locally normalized foundation geometry and real sparse LiDAR for metric scale. Time Surfaces and E-RAFT provide established event representations; the contribution is the transfer pipeline that trains an Event-LiDAR student \mbox{without requiring RGB or the foundation model at inference}.}

%% file: Overview.tex
\section{System Overview}

\rev{This section formulates ELF-Net as a transfer problem between visual foundation geometry and physical Event-LiDAR sensing. RGB and a depth foundation model are available only during training; at inference, the model estimates dense metric depth from sparse LiDAR and events alone. The system therefore treats the foundation model as a dense geometric reference, events as the high-temporal-resolution structural carrier, and LiDAR as the metric anchor.}
\subsection{Problem Formulation}

\rev{The core objective is to train a network, $F(\cdot)$, that estimates a globally dense depth map, $\mathbf{D}$, with absolute scale. At \textbf{inference time}, the network relies \emph{only} on sparse LiDAR measurements, $\mathbf{L}$, and an asynchronous event stream, $\mathbf{E}$, \mbox{from the physical Event-LiDAR sensor suite}.}
\begin{equation}
    \mathbf{D} = F(\mathbf{L}, \mathbf{E})
\end{equation}

To achieve this, we leverage synchronous RGB images, $\mathbf{I}_R$, as \textbf{privileged information} available exclusively during training. A frozen depth foundation model $f_m$ processes $\mathbf{I}_R$ and generates a dense pseudo depth map, $\mathbf{D}_m=f_m(\mathbf{I}_R)$. This map is not metric ground truth; instead, it provides a \rev{per-pixel} geometric reference for \rev{full-image} surface continuity and depth discontinuities. We use \emph{Pseudo-LiDAR} to denote sparse depth sampled from $\mathbf{D}_m$ with a LiDAR scan mask, not a reconstructed 3D point cloud. \rev{This design exposes the student to dense geometric organization while matching the target LiDAR scan pattern.}

\rev{The network is optimized sequentially in two stages. Stage~1 learns from Pseudo-LiDAR pairs, and Stage~2 initializes from the pretrained parameters and adapts them using real sparse LiDAR, motion-aware event features, and \mbox{structure-guided metric supervision}:}
\begin{equation}
\rev{
\begin{aligned}
\theta_{\mathrm{pre}}
&= \arg\min_{\theta}
\mathcal{L}_{\mathrm{pre}}(\mathbf{D}_f,\mathbf{D}_m),\\
\theta^{\star}
&= \arg\min_{\theta}
\mathcal{L}_{\mathrm{sgm}}(\mathbf{D},\mathbf{D}_m,\mathbf{D}^{\mathrm{sparse}}).
\end{aligned}}
\end{equation}
\rev{Here, $\theta_{\mathrm{pre}}$ denotes the Stage~1 parameters, which initialize the Stage~2 optimization that produces $\theta^{\star}$. The first objective transfers dense foundation geometry, whereas the second combines local structural guidance with sparse metric calibration.}

\subsection{ELF-Net System Overview}

We propose \textbf{ELF-Net (Event-LiDAR Fusion Network)}, \rev{a transfer framework that makes visual foundation geometry usable by lightweight physical sensors}. The system works with \rev{low-cost} sensors, such as a 16-line LiDAR and an event camera, by learning dense structure without dense LiDAR labels and \mbox{producing metric depth without RGB at inference}.

\rev{Figure~\ref{fig:two_stage_training_pipeline} summarizes the two training stages:}

\noindent $\bullet$ \textbf{Pretraining with Pseudo-LiDAR (\S4):} \rev{An edge-preserving Time Surface and scan-pattern Pseudo-LiDAR expose the student to sparse inputs and \mbox{dense targets without flow channels}.}

\noindent $\bullet$ \textbf{Structure-Guided Metric Depth Learning (\S5):} \rev{The pretrained student is adapted with motion-aware event features and real sparse LiDAR. Locally normalized foundation depth guides structure, and valid LiDAR pixels supervise metric depth.}

\rev{Across these stages, the established event representations provide the student input, while \mbox{two mechanisms realize the transfer}:}

\noindent $\bullet$ \textbf{\rev{Event Representation (\S4.1 and \S5):}} \rev{An established Time Surface supports pretraining, and frozen E-RAFT event-flow channels are added during metric adaptation and inference.}

\noindent $\bullet$ \textbf{Pseudo-LiDAR Pretraining (\S4.2-\S4.4):} \rev{We mask dense pseudo depth $\mathbf{D}_m$ to pretrain the Event-LiDAR student.}

\noindent $\bullet$ \textbf{Structure-Guided Metric Objective (\S5):} \rev{Local foundation geometry constrains structure, and sparse LiDAR \mbox{measurements preserve metric scale}.}

\begin{figure}[!t]
    \centering
    \vspace{0.02cm}
    \includegraphics[width=0.99\columnwidth]{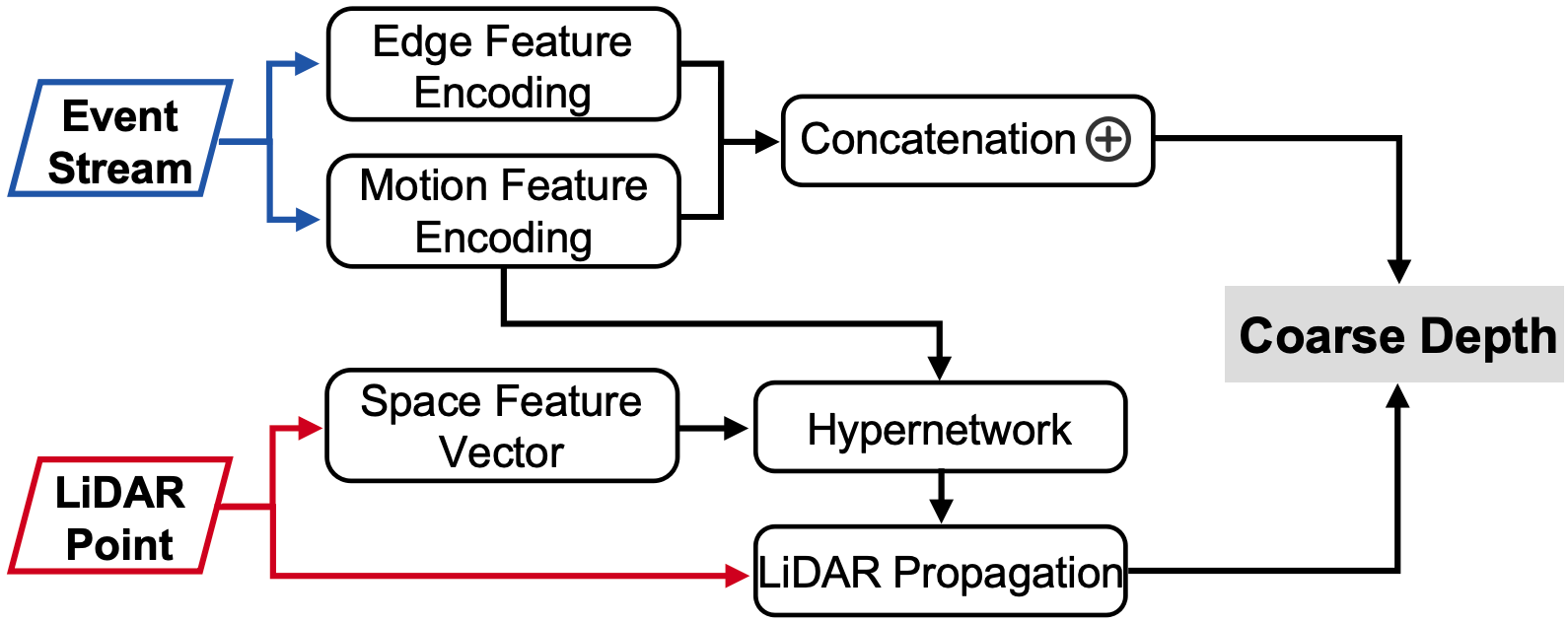}
    \caption{\rev{Event-guided Pseudo-LiDAR densification in the student network.}
    \textnormal{The block connects \S4.1 event encoding with the \S4.4 propagation module for coarse depth.}}
    \Description{A block diagram shows event features guiding propagation from sparse Pseudo-LiDAR samples to a coarse dense depth map.}
    \label{fig:pseudo_lidar_densification}
    \vspace{-0.08cm}
\end{figure}

%% file: Design.tex
\section{Pretraining with Pseudo-LiDAR}
\label{sec:pretraining_pseudo_lidar}

This section describes the first transfer stage. \rev{Rather than treating pseudo depth as a synthetic label set, ELF-Net converts dense foundation geometry into a sensor-aligned Event-LiDAR learning problem. Synchronized RGB provides dense pseudo depth only during training; scan masks create scan-pattern-matched sparse inputs while preserving full-image supervision.} ELF-Net learns how event contours and sparse range recover dense layout before seeing noisy physical LiDAR. \rev{Figure~\ref{fig:two_stage_training_pipeline} connects this \mbox{pretraining stage to metric adaptation in \S5.}}

\subsection{\texorpdfstring{\rev{Event Representation for \mbox{Cross-Modal Training}}}{Event Representation for Cross-Modal Training}}
\label{sec:event_encoding}

The goal of \S4.1 is to make asynchronous events compatible with dense \rev{frame-level} supervision from the foundation model. Directly matching raw events to foundation model depth is structurally mismatched because events are sparse, \rev{polarity-based}, and temporally asynchronous. During Pseudo-LiDAR pretraining, we use only an \rev{edge-preserving} event representation without optical flow channels. This keeps the pretraining target focused on static geometric alignment between event contours, \mbox{Pseudo-LiDAR samples, and foundation model depth.}

The raw event stream $\mathcal{E}$ is an asynchronous sequence:
\begin{equation}
    e_k = (x_k, y_k, t_k, p_k),
\end{equation}
where $(x_k,y_k)$ is the pixel location, $t_k$ is the timestamp, and $p_k \in \{+1,-1\}$ is the polarity. For each synchronized RGB/LiDAR timestamp $t_s$, we collect events in a causal window $[t_s-\Delta t,t_s]$. Positive and negative events update separate last event buffers, which prevents opposite polarity edges from canceling during accumulation. The two buffers are normalized independently and merged into a polarity balanced Time Surface (TS) used for pretraining:
\begin{equation}
    \mathbf{E}_{\text{pre}} = \mathbf{TS},
\end{equation}
where $\mathbf{E}_{\text{pre}}$ is the event tensor used in the Pseudo-LiDAR stage.

The Time Surface is resized to the depth map resolution and normalized per sample with robust clipping followed by \rev{zero-mean} scaling. This prevents the network from relying on raw event counts, which vary with texture, ego motion, exposure, and sensor contrast threshold. The resulting tensor emphasizes \rev{cross-sensor} geometry rather than raw firing statistics.

\noindent \textbf{Edge Structure.}
The Time Surface $\mathbf{TS}$ emphasizes recent event activity through exponential decay~\cite{lagorce2017hots}:
\begin{equation}
    \mathbf{TS}(x, y, t) =
    \exp \left( -\frac{t - t_{\text{last}}(x, y)}{\tau} \right).
\end{equation}
where $t_{\text{last}}(x,y)$ is selected from the polarity specific buffer after normalization, and $\tau$ controls temporal decay. These contours are \rev{an event-based counterpart} of \rev{\mbox{RGB edges used for depth guidance.}}

\noindent \textbf{Stage Specific Motion Channels.}
Optical flow is not used in the Pseudo-LiDAR pretraining stage. In the metric learning stage of \S5 and at inference time, we augment the Time Surface with \rev{event-based} optical flow channels $(\mathbf{V}_x,\mathbf{V}_y)$ estimated by \rev{E-RAFT}~\cite{gehrig2021raft}:
\[
    \mathbf{E}_{\text{feat}} =
    \left[ \mathbf{TS} \oplus \mathbf{V}_x \oplus \mathbf{V}_y \right],
\]
where $\oplus$ denotes \rev{channel-wise} concatenation. E-RAFT consumes the same event window as the Time Surface and outputs a dense 2D flow field at the synchronized depth resolution. Its weights are frozen during metric learning, so gradients from the depth losses update only the Event-LiDAR student. We normalize the horizontal and vertical flow by image size before concatenation, making the representation comparable across resolutions.

\rev{This representation is intentionally minimal because its purpose is not to recreate RGB, but to retain geometric evidence that survives across sensing modalities. It introduces no RGB texture or semantic labels into the inference input; instead, it preserves contours, discontinuities, and, after metric adaptation, coherent motion regions. The resulting event-derived representation is temporally aligned with the RGB/LiDAR supervision and receives foundation-depth supervision during training, while remaining computable without RGB at inference.}

\begin{figure}[!t]
    \centering
    \vspace{0.02cm}
    \includegraphics[width=0.98\linewidth]{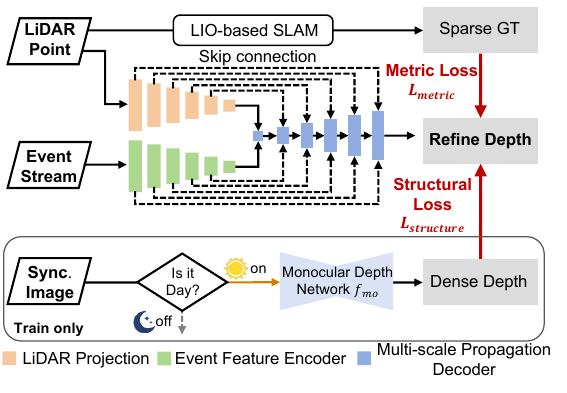}
    \vspace{0.02cm}
    \caption{Multiscale Event-LiDAR fusion network used in \S5.
    \textnormal{\rev{The same student backbone is pretrained with Pseudo-LiDAR in \S4 and adapted through structure-guided metric depth learning in \S5. It fuses event features and sparse depth through a residual encoder-decoder, then refines the output after sparse-depth reinsertion.}}}
    \Description{A multiscale encoder-decoder fuses event features with sparse LiDAR, predicts dense depth, reinserts valid sparse measurements, and refines the output.}
    \label{fig:event_lidar_fusion_network}
    \vspace{-0.08cm}
\end{figure}

\subsection{Pseudo Depth and Pseudo-LiDAR}
\label{sec:pseudo_lidar_simulation}

Once events are encoded into a \rev{structure-preserving} representation, we use a depth foundation model as a reference available only during training. Given a synchronized RGB frame $\mathbf{I}_R$, frozen Depth Anything V2~\cite{yang2024depth} serves as $f_m$:
\begin{equation}
    \mathbf{D}_m = f_m(\mathbf{I}_R).
\end{equation}
We do not treat $\mathbf{D}_m$ as the final metric target because monocular depth can contain scale and shift ambiguity. Instead, it creates scalable pretraining data at low annotation cost.

We use $\mathbf{D}_m$ as a dense \emph{shape field}, treating it as local geometry rather than a metrically exact label. Even with imperfect scale, its ordering and boundary placement encode \rev{contour-to-surface} regularities: roads form smooth surfaces, vehicles create discontinuities, and thin objects retain silhouettes. These cues are only hinted at by events and are often missed by sparse LiDAR when few scan lines intersect an object. Pseudo depth therefore supplies dense spatial organization before metric adaptation.

For a target sparse LiDAR configuration $r$ (e.g., 16, 32, or 64 scan lines), we simulate Pseudo-LiDAR by sampling the dense foundation model depth with a scan mask $\mathbf{M}_r$:
\begin{equation}
    \widetilde{\mathbf{L}}_r = \mathbf{M}_r \odot \mathbf{D}_m ,
\end{equation}
where $\odot$ denotes elementwise masking. In this paper, \emph{Pseudo-LiDAR} means sparse depth sampled from foundation model pseudo depth with a LiDAR scan mask; it is not a reconstructed 3D point cloud. This produces training pairs $(\mathbf{E}_{\text{pre}}, \widetilde{\mathbf{L}}_r, \mathbf{D}_m)$: the student receives \rev{edge-only} event structure and sparse Pseudo-LiDAR, while $\mathbf{D}_m$ supplies dense supervision.

The scan mask encodes both the nominal number of scan lines and the valid pixel pattern after projection. \rev{In the reported scan-pattern study, each model uses one value of $r$ (16, 32, or 64 lines); masks are not mixed across these nominal resolutions within a model.} This exposes the student to range sensing geometry before \S5 introduces real LiDAR noise, missing returns, and \mbox{calibration residuals from physical sensing.}

\subsection{Pseudo-LiDAR Pretraining Objective}
\label{sec:pretraining_objective}

During pretraining, ELF-Net predicts dense depth from the edge only event representation and simulated sparse LiDAR:
\begin{equation}
    \mathbf{D}_f = f_{\theta}(\widetilde{\mathbf{L}}_r, \mathbf{E}_{\text{pre}}).
\end{equation}
We optimize an L1 loss against the pseudo depth:
\begin{equation}
    \mathcal{L}_{\text{pre}} =
    \frac{1}{|\Omega|}\sum_{i \in \Omega}
    \left\| \mathbf{D}_{f,i} - \mathbf{D}_{m,i} \right\|_1 ,
\end{equation}
where $\Omega$ denotes the image domain.

\rev{This objective is designed to expose the Event-LiDAR student to dense geometry before physical-LiDAR adaptation. Event edges indicate possible boundaries, sparse samples provide a few depths, and the foundation target supplies a dense training signal; \mbox{optical flow is excluded at this stage.}}

Real dense labels are scarce in the target regimes, and dense LiDAR is difficult to mount on small robots or UAVs. We therefore use foundation pseudo depth during pretraining without assuming reliable RGB online. \rev{Section~\ref{sec:impact_sparsity} examines the sensitivity of this stage to the simulated scan pattern.}

\subsection{Event-LiDAR Student Fusion Network}
\label{sec:event_lidar_student}

The same student architecture is used in pretraining and in the real metric learning stage of \S5. It first turns sparse depth into a coarse dense map through \rev{event-guided} propagation. Let $\mathbf{E}_*$ denote the \rev{stage-specific} event tensor: $\mathbf{E}_{\text{pre}}$ during pretraining and $\mathbf{E}_{\text{feat}}$ during \S5. Let $\mathcal{P}_v$ be valid sparse depth pixels and $N(i)\subset\mathcal{P}_v$ be the selected source pixels around target pixel $i$. We encode each \rev{source-target} pair with event features, source depth, and a spatial offset $\mathbf{O}_{ij}=(\Delta x,\Delta y,\|\Delta\|_2)$. We compute the propagated depth as
\begin{equation}
    \mathbf{D}'_{i} =
    \sum_{j \in N(i)} \omega_{ij}
    (\alpha_{ij}\mathbf{L}_j + \beta_{ij}).
\end{equation}
The affine parameters are generated by a shared hypernetwork $\mathcal{F}$:
\begin{equation}
    \{\alpha_{ij}, \beta_{ij}, \omega_{ij}\} =
    \mathcal{F}\left(
    \mathbf{E}_{*,i} \oplus
    \mathbf{E}_{*,j} \oplus
    \mathbf{L}_j \oplus
    \mathbf{O}_{ij}
    \right).
\end{equation}
Here $\mathbf{L}$ denotes either Pseudo-LiDAR $\widetilde{\mathbf{L}}_r$ during pretraining or real LiDAR during \S5. The hypernetwork is implemented as a small MLP shared across all target pixels; its weight logits are normalized over $N(i)$ before forming $\omega_{ij}$. \rev{The event representation lets the model condition propagation on boundaries during pretraining and on coherent motion after \mbox{flow channels are introduced in \S5.}}

An \rev{$S$-scale U-Net-style encoder-decoder} $\mathcal{G}_{\text{fuse}}$~\cite{ronneberger2015unet} fuses the coarse map $\mathbf{D}'$, the valid depth mask, and $\mathbf{E}_*$. At scale $s$, the encoder downsamples by $2^s$, projects features to $C_s$ channels, and passes skip features to the decoder. The decoder estimates an additive residual correction to the coarse depth~\cite{he2016deep}:
\begin{equation}
    \mathbf{D}'' = \mathbf{D}' + \Delta\mathbf{D}.
\end{equation}
A \rev{CSPN++-style} refinement module~\cite{cheng2020cspn++} then iterates local propagation with learned affinities. At iteration $t$, a $k\times k$ kernel updates each pixel from its neighborhood and a \mbox{confidence gate reinserts valid measurements:}
\begin{equation}
    \mathbf{D}^{t+1}_{i} =
    \gamma_i \mathbf{L}_i +
    (1-\gamma_i)\sum_{q \in \mathcal{K}_k(i)}
    \kappa_{iq}\mathbf{D}^{t}_{q},
\end{equation}
where $\kappa$ is normalized within the local kernel and $\gamma_i$ is active only when a valid sparse measurement exists. After this pretraining stage, the depth foundation model and Pseudo-LiDAR simulator are removed from the inference path. Their structural priors remain encoded in $f_{\theta}$ and are further calibrated with real \mbox{metric supervision in the next stage (\S5).}

This architecture matches the two sources of evidence available at inference, where LiDAR provides sparse but trustworthy metric anchors and events provide dense structural cues around edges and moving objects. The propagation branch respects sparse range measurements and prevents the prediction from becoming unconstrained, while the event branch decides where propagation should stop or continue. The residual decoder corrects remaining errors at multiple scales instead of hallucinating depth from scratch, keeping the prediction tied to physical measurements while retaining dense learned structure. Thus, the foundation prior is internalized as \rev{event-guided} propagation behavior in the student network.

%% file: loss.tex
\section{Structure-Guided Metric \mbox{Depth Learning}}
\label{sec:structure_guided_metric_depth}

\begin{figure}[!t]
    \centering
    \vspace{0.02cm}
    \includegraphics[width=1.0\linewidth]{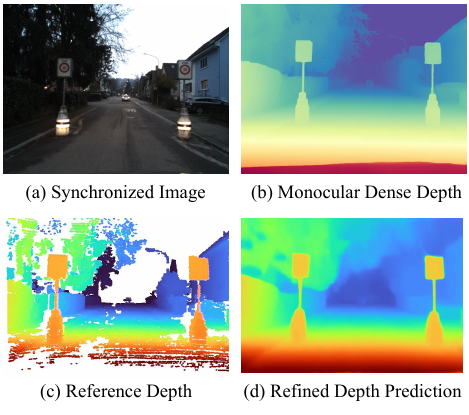}
    \vspace{0.02cm}
    \caption{\rev{Example of structure-guided depth refinement.}
    \textnormal{\rev{(a) Synchronized RGB image. (b) Monocular dense depth. (c) Reference depth. \mbox{(d) Refined depth prediction.}}}}
    \Description{Four images of one road scene show the synchronized RGB image, monocular dense depth, reference depth with missing pixels, and refined depth prediction.}
    \label{fig:loss}
    \vspace{-0.08cm}
\end{figure}

The Pseudo-LiDAR pretraining stage in \S4 teaches the student how sparse range should spread along \rev{event-supported} surfaces using \rev{edge-only} Time Surface inputs. This section grounds that transferred visual geometry in physical measurements. The target changes from foundation model pseudo depth to calibrated depth from real sparse LiDAR, and the event representation is augmented with flow channels for dynamic boundaries. It uses the multiscale student network shown in Fig.~\ref{fig:event_lidar_fusion_network}; \rev{Fig.~\ref{fig:loss} illustrates the monocular reference and refined prediction for one scene.} The foundation model now provides local structure after scale is removed, while real sparse LiDAR supplies \mbox{metric anchors through valid projected measurements.}

ELF-Net learns dense metric depth by satisfying both the structural reference and the valid sparse measurements:
\begin{equation}
    \mathbf{D} = f_{\theta}(\mathbf{L}, \mathbf{E}_{\text{feat}}),
\end{equation}
where $\mathbf{L}$ is the real sparse LiDAR map and $\mathbf{E}_{\text{feat}}$ is the \rev{motion-aware} event representation used by the student.

This stage is not a simple continuation of pseudo depth fitting. The input sparse map is now produced by a physical sensor, with projection sparsity, missing returns, synchronization residuals, and motion compensation errors. \rev{Fine-tuning} therefore calibrates the propagation learned in \S4 against real valid pixels while retaining local shape constraints between those pixels.

\subsection{Foundation Model Structural Guidance}
\label{sec:foundation_struct_guidance}

The depth foundation model is used again in this stage, but its role differs from \S4. Instead of creating Pseudo-LiDAR inputs, it provides a dense reference $\mathbf{D}_m$ for local shape comparisons: layout, boundary ordering, and surface trend. We avoid treating $\mathbf{D}_m$ as metric ground truth because \mbox{monocular depth is not metrically calibrated.}

Inspired by Metric3D's random proposal normalization loss~\cite{yin2023metric3d}, we use local normalization to transfer scale-invariant shape. At each prediction scale, we sample $N_p$ paired patches of size $h_p\times w_p$ from $\mathbf{D}_s$ and $\mathbf{D}_m$. We draw centers uniformly and from high-gradient locations in $\mathbf{D}_m$ to cover both smooth surfaces and depth boundaries. For a patch $\mathbf{d}$, we center it at its median and \mbox{scale it by the median absolute deviation:}
\begin{equation}
    \widehat{\mathbf{d}} =
    \frac{\mathbf{d} - \text{median}(\mathbf{d})}
    {\text{median}(|\mathbf{d} - \text{median}(\mathbf{d})|) + \epsilon}.
\end{equation}
The \rev{patch-level} structural loss is:
\begin{equation}
    \mathcal{L}_{\text{patch}}^{(i)} =
    \left\|
    \widehat{\mathbf{d}}_{\text{pred}}^{(i)}
    -
    \widehat{\mathbf{d}}_{m}^{(i)}
    \right\|_1 .
\end{equation}
The full structural loss across $S$ prediction scales is:
\begin{equation}
    \mathcal{L}_{\text{struct}} =
    \sum_{s=0}^{S-1}\delta_s
    \left(
    \frac{1}{N_p}\sum_{i=1}^{N_p}
    \mathcal{L}_{\text{patch}}^{(i)}
    \right),
\end{equation}
where $\delta_s$ is the weight for scale $s$. In practice, coarse scales receive low frequency layout constraints, while fine scales receive boundary and thin structure constraints. Because normalization is local to each patch, a globally biased monocular prediction does not pull the student away from LiDAR scale; only relative ordering, slopes, and discontinuities are compared. Thus the foundation model acts as a structural critic, and real LiDAR supervises absolute distance.

\subsection{Sparse LiDAR Metric Calibration}
\label{sec:loss_metric}

\rev{The second supervision signal is the projected sparse LiDAR reference $\mathbf{D}^{\text{sparse}}$, represented by the valid-pixel set $\mathcal{P}_v$ after synchronization and motion compensation.}

For each scale $\mathbf{D}_s$, we upsample the prediction with $\mathcal{U}_s$ and compute an L1 loss only on valid LiDAR pixels:
\begin{equation}
    \mathcal{L}_{\text{metric}} =
    \sum_{s=0}^{S-1}
    \sum_{i \in \mathcal{P}_v}
    \lambda_s
    \left\|
    \mathbf{D}^{\text{sparse}}_i
    -
    \mathcal{U}_s(\mathbf{D}_s)_i
    \right\|_1 ,
\end{equation}
where $\lambda_s$ is the metric loss weight at scale $s$. The mask $\mathcal{P}_v$ blocks missing or invalid returns from contributing gradients. During refinement, these same valid pixels are reinserted after local propagation, so the decoder cannot smooth away reliable range observations when the structural loss favors a \mbox{visually plausible but metrically incorrect surface.}

\subsection{Overall Training Objective}
\label{sec:structure_metric_objective}

\rev{The overall training objective combines the two losses:}
\begin{equation}
    \mathcal{L}_{\text{sgm}} =
    \lambda_{\text{metric}}\mathcal{L}_{\text{metric}}
    +
    \mathbb{I}_{\text{rgb}}
    \lambda_{\text{struct}}\mathcal{L}_{\text{struct}} .
\end{equation}
Here, $\mathbb{I}_{\text{rgb}}$ gates foundation model guidance. It is set to 1 only when the synchronized RGB image passes reliability checks for exposure and motion blur. When the image fails these checks, training uses the valid LiDAR term alone. This prevents unreliable foundation depth from supervising the student.
\rev{Samples that fail the check therefore retain metric LiDAR supervision but receive no foundation structural loss.}

\rev{At inference, the training-only path is removed: no RGB image, foundation model, Pseudo-LiDAR simulator, or structural loss is evaluated. The student receives only $\mathbf{L}$ and $\mathbf{E}_{\text{feat}}$ from physical sensors, while its learned weights \mbox{preserve event-guided propagation.}}

%% file: implementation.tex
\section{Implementation} \label{I}

\subsection{Platform Implementation}

\rev{We evaluate ELF-Net using two complementary data sources: self-collected UAV/UGV data provide quantitative real-world results under normal light, low light, and high-speed motion, while a large-scale public benchmark \mbox{supports standardized evaluation.}}

\subsubsection{Custom Platform}
\label{sec:custom_platform}

\begin{figure}[t]
    \centering
        \includegraphics[width=0.98\linewidth]{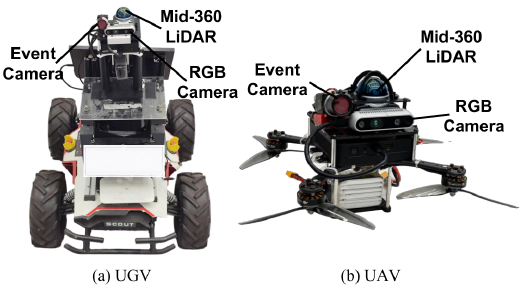} %
        \vspace{0.03cm}
    \caption{Real-world Event-LiDAR platform setup.
    \textnormal{The UGV and UAV carry sparse LiDAR, event, and RGB sensors for data collection; ELF-Net uses only events and sparse range at inference.}}
    \Description{Photographs and a schematic show the UAV and UGV platforms carrying event, LiDAR, and RGB sensors.}
    \label{fig:implementation}
    \vspace{-0.08cm}
\end{figure}

\rev{As illustrated in Fig.~\ref{fig:implementation}, we integrate a common sensing platform onto UAV and UGV systems. The platform records three synchronized sensing modalities; a LiDAR-IMU trajectory is used \mbox{separately to construct the offline reference:}}

\noindent $(i)$ \textbf{Event Camera:} A \textbf{Prophesee EVK4 HD} with an IMX636ES sensor records events at $1280 \times 720$ pixels. The manufacturer reports a low-light cutoff of 0.08~lux under its test conditions~\cite{prophesee2022evk4}.

\noindent $(ii)$ \textbf{Sparse LiDAR:} A \textbf{Livox Mid-360} LiDAR, which provides the sparse and lightweight depth measurements ($\mathbf{L}$ input) \mbox{required by our system at inference time.}

\noindent $(iii)$ \textbf{RGB Camera:} A synchronized RGB camera is used only for data collection and foundation model supervision during training. It is not used by ELF-Net during inference.

\noindent $(iv)$ \textbf{\rev{Offline Reference:}} \rev{FAST-LIO2~\cite{xu2022fastlio2} registers scans using LiDAR and IMU measurements. We project the registered map into the event image using the calibrated extrinsics and intrinsics and retain the nearest range at each valid pixel. The resulting map serves as a registered reference. ELF-Net uses events and sparse LiDAR at inference.}

\noindent \textbf{\rev{Data collection.}}
\rev{Using these UAV and UGV platforms, we collected more than 100~GB of synchronized event, LiDAR, and RGB data across multiple rounds. The retained dataset contains 26 recording sequences, including 17 with complete three-modality streams, and covers daytime, low-light, nighttime, and \mbox{fast-motion data-collection runs.}}

\noindent \textbf{Projection and synchronization.}
All modalities are aligned to the event camera image plane before training. For each LiDAR point, we compensate motion using the closest pose from the LiDAR inertial trajectory, transform it with the calibrated LiDAR to event extrinsics, and project it using the event camera intrinsics. Points outside the image, behind the camera, or with invalid range are discarded. If multiple points project to the same pixel, we keep the nearest valid range to avoid background leakage at depth discontinuities. The resulting sparse map $\mathbf{L}$ and valid mask $\mathcal{P}_v$ are timestamped at the synchronized RGB/LiDAR frame time used by the event window in \S4.1.
The LiDAR coverage statistics discussed in \S\ref{sec:impact_sparsity} use this projection rule to measure valid pixel occupancy for representative 128-line and 16-line patterns.

\begin{figure}[t]
    \centering
        \includegraphics[width=0.98\linewidth]{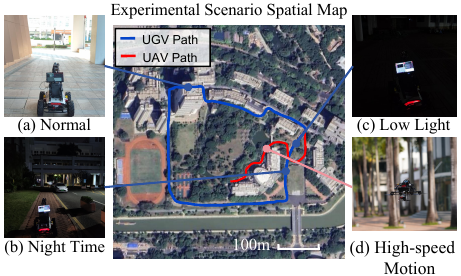}
        \vspace{0.03cm}
    \caption{Experimental scenarios and route map.
    \textnormal{The custom collection covers normal, nighttime, low light, and fast motion runs along UGV and UAV routes.}}
    \Description{Photographs and route maps summarize UAV and UGV data collection under normal light, low light, nighttime, and fast motion.}
    \label{fig:scenario}
    \vspace{-0.08cm}
\end{figure}

\subsubsection{Public Benchmark: DSEC}
\label{sec:dsec_dataset}

In addition to our \rev{custom-collected} data, we train and evaluate our method on the \rev{large-scale} \textbf{DSEC dataset}~\cite{gehrig2021dsec}. This public benchmark \rev{contains diverse driving sequences spanning dense urban environments and fast motion in natural scenes.} The DSEC sensor suite includes the following synchronized modalities:

\begin{figure*}[!t]
    \centering
    \includegraphics[width=0.98\textwidth,trim=8.25545bp 631.387bp 15.868bp 56.259bp,clip]{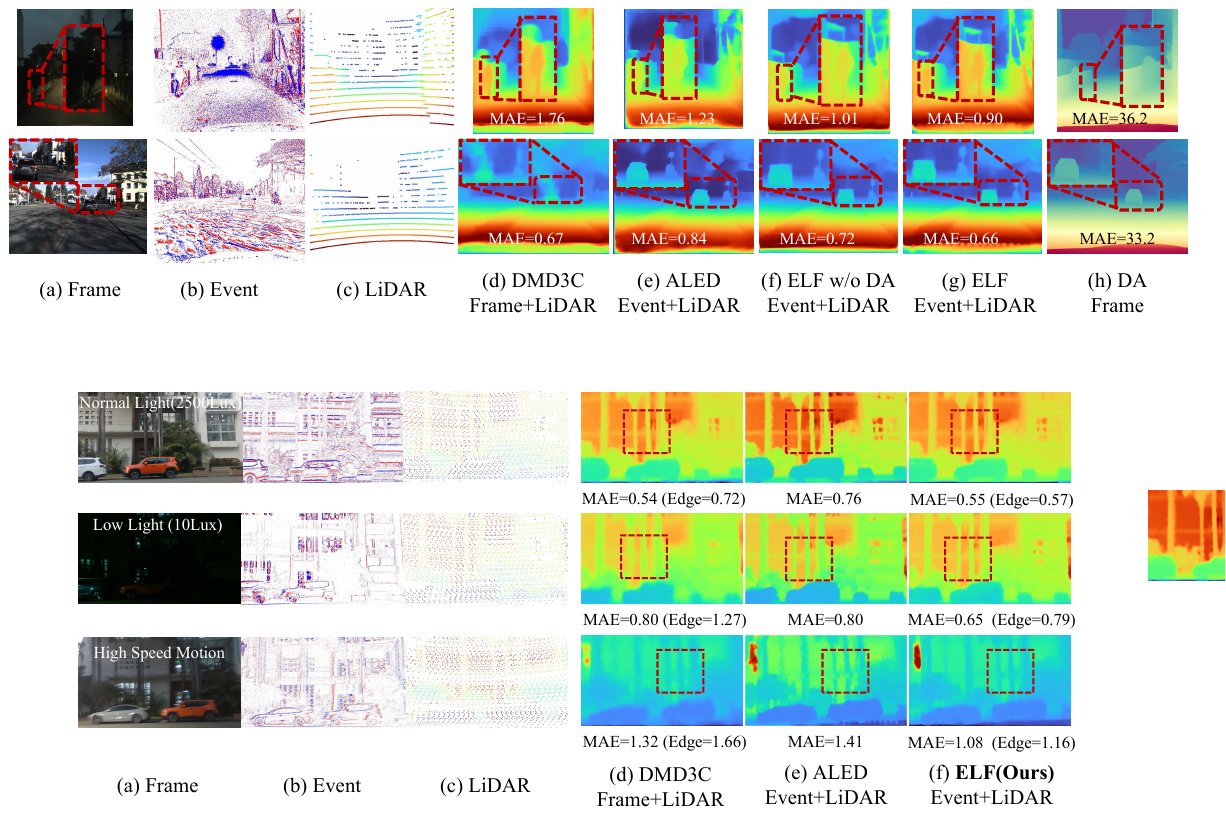}
    \vspace{0.02cm}
    \caption{\rev{Scene-level comparisons on the public DSEC dataset under low-light (top row) and normal-light (bottom row) conditions.}
    \textnormal{
    Columns show inputs: (a) Frame, (b) Event, (c) Sparse LiDAR; and results from: (d) DMD3C (RGB+LiDAR), (e) ALED (Event+LiDAR), (f) ELF-Net w/o structure guidance, (g) \textbf{ELF-Net (Ours)}, and (h) monocular depth from Depth Anything v2. \rev{\mbox{Displayed values report disparity MAE in pixels for the shown DSEC scenes.}}
    }}
    \Description{Two rows from the public DSEC dataset compare frame, event, and sparse LiDAR inputs with depth predictions from DMD3C, ALED, an ELF-Net ablation, full ELF-Net, and Depth Anything v2 under low and normal light. Annotations report disparity MAE in pixels.}
    \label{fig:qualitative_results}
    \vspace{-0.08cm}
\end{figure*}

\noindent $(i)$ \textbf{Event Camera (EV):} Two \textbf{Prophesee Gen3.1} sensors, which provide asynchronous event streams ($640 \times 480$ pixels) that are temporally aligned with all other sensors.

\noindent $(ii)$ \textbf{Sparse LiDAR:} A \textbf{Velodyne VLP-16} LiDAR, which provides 16-line sparse depth measurements.

\noindent $(iii)$ \textbf{Disparity reference:} DSEC provides disparity in the rectified left camera frame. We evaluate at pixels with valid reference disparity.

\subsection{Training Details}

\noindent \textbf{\rev{Implementation details.}}
We implement ELF-Net in PyTorch and train it on a workstation equipped with six NVIDIA A6000 GPUs. We use the AdamW optimizer with an initial learning rate of $5 \times 10^{-4}$ and a weight decay of 0.05. We adopt a Noise-One-Cycle-Cosine learning rate schedule, which smoothly anneals the learning rate to zero with a cosine policy. The model is trained for 60 epochs with a batch size of 4 during training and 2 during evaluation. To ensure fair comparison and reproducibility, we fix the random seed to 1. The final model parameters are obtained with an Exponential Moving Average (EMA) scheme using a decay of 0.9999 for the released checkpoint.

%% file: Evaluation.tex
\definecolor{rowgray}{gray}{0.95}      %
\definecolor{headergray}{gray}{0.90}   %
\definecolor{confgray}{gray}{0.5}      %

\section{Evaluation} \label{6}

\newcommand{\method}[3]{%
    #1\textsubscript{\textcolor{gray}{[#2]}}~#3%
}

\begin{table*}[t]
\centering
\caption{Quantitative \rev{comparison on our author-defined DSEC evaluation split}.
Metrics: 1PE/2PE ($>1/2$px error rate), mean absolute error (MAE), and root mean squared error (RMSE); lower values are better for all metrics.}
\label{tab:sota_comparison_final}
\vspace{-0.08cm}

\setlength{\tabcolsep}{3pt}
\renewcommand{\arraystretch}{1.35}

\resizebox{\textwidth}{!}{%
\begin{tabular}{ll || cccc || cccc || cccc}
\hline \hline
\rowcolor{gray!15}
 & & \multicolumn{4}{c||}{\textbf{Full Set}} & \multicolumn{4}{c||}{\textbf{Night}} & \multicolumn{4}{c}{\textbf{\rev{Daytime}}} \\
\rowcolor{gray!15}
\textbf{Modality} & \textbf{Method} & \textbf{1PE}$\downarrow$ & \textbf{2PE}$\downarrow$ & \textbf{MAE}$\downarrow$ & \textbf{RMSE}$\downarrow$ & \textbf{1PE}$\downarrow$ & \textbf{2PE}$\downarrow$ & \textbf{MAE}$\downarrow$ & \textbf{RMSE}$\downarrow$ & \textbf{1PE}$\downarrow$ & \textbf{2PE}$\downarrow$ & \textbf{MAE}$\downarrow$ & \textbf{RMSE}$\downarrow$ \\
\hline \hline

\rowcolor{gray!5}
EV & \method{E2Depth}{3DV20}{\cite{hidalgo2020learning}}
& 76.66 & 57.40 & 3.82 & 5.22 & 78.90 & 60.72 & 4.20 & 5.71 & 75.49 & 55.65 & 3.40 & 4.69 \\

RGB & \method{DA-V2}{NeurIPS24}{\cite{yang2024depth}}
& 70.59 & 45.85 & 2.64 & 4.14 & 75.10 & 52.60 & 3.06 & 4.64 & 65.72 & 38.54 & 2.19 & 3.50 \\

\rowcolor{gray!5}
Event+RGB & \method{RAMNet}{RAL21}{\cite{RAL21Gehrig}}
& 69.21 & 47.03 & 2.95 & 4.21 & 72.80 & 50.99 & 3.13 & 4.40 & 67.32 & 44.95 & 2.76 & 3.99 \\

RGB+LiDAR & \method{DMD3C}{CVPR25}{\cite{liang2025distilling}}
& 25.10 & 13.01 & 1.20 & 2.59 & 28.62 & 16.21 & 1.44 & 3.03 & 21.27 & 9.55 & 0.95 & 2.10 \\

\rowcolor{gray!5}
Event+LiDAR & \method{ALED}{SCIA23}{\cite{Brebion2023LearningTE}}
& 25.60 & 11.51 & 1.05 & 2.36 & 30.77 & 15.18 & 1.29 & 2.81 & 22.88 & 9.58 & 0.92 & 2.09 \\

Event+LiDAR & \method{DELTA}{CVPRW25}{\cite{Brebion2025DELTADD}}
& 21.30 & 8.23 & 0.87 & 1.92 & 26.26 & 11.46 & 1.05 & 2.27 & 18.70 & 6.53 & 0.77 & 1.71 \\

\rowcolor{gray!5}
Event+LiDAR & \textbf{ELF-Net (Ours)}
& \rev{\textbf{16.68}} & \rev{\textbf{6.66}} & \rev{\textbf{0.71}} & \rev{\textbf{1.59}} & \rev{\textbf{19.19}} & \rev{\textbf{8.15}} & \rev{\textbf{0.80}} & \rev{\textbf{1.77}} & \rev{\textbf{13.95}} & \rev{\textbf{5.04}} & \rev{\textbf{0.61}} & \rev{\textbf{1.39}} \\

\hline \hline
\end{tabular}%
}
\vspace{-0.10cm}
\end{table*}

\rev{We use a held-out DSEC split for standardized quantitative evaluation and self-collected UAV/UGV data for quantitative real-world evaluation. After defining the protocol in \S\ref{6.1}, we compare ELF-Net with representative baselines (\S\ref{7.2}), analyze its event representation and training objective (\S\ref{7.3}), and characterize performance across operating conditions and computational budgets (\S\ref{7.4}).}

\subsection{Experimental Methodology} \label{6.1}

We train and evaluate on DSEC, an event-based driving benchmark with $640 \times 480$ event streams, synchronized RGB frames, and LiDAR~\cite{gehrig2021dsec}. \rev{We split its 41 public training sequences into 36 for training (21,844 samples) and 5 for evaluation (4,540 samples). Stage-2 metric supervision uses sparse LiDAR maps. Evaluation uses the public disparity maps at pixels with valid reference values.}

\rev{We additionally use the custom-collected dataset for quantitative real-world evaluation. Figure~\ref{fig:implementation} shows the platform, Fig.~\ref{fig:scenario} summarizes the collection scenarios, and Fig.~\ref{fig:comp} reports disparity MAE under normal light, low light, and high-speed motion. Let $\Omega_{\mathrm{ref}}$ denote valid reference pixels. For predicted disparity $\hat d$ and reference disparity $d_{\mathrm{ref}}$, we report $\mathrm{MAE}=|\Omega_{\mathrm{ref}}|^{-1}\sum_{p\in\Omega_{\mathrm{ref}}}|\hat d(p)-d_{\mathrm{ref}}(p)|$ in pixels; regional MAE uses $\Omega_{\mathrm{ref}}\cap R$ for the marked region $R$. Values below each prediction cover all valid reference pixels in the displayed image, and \mbox{red values cover the marked challenging regions.}}

\noindent \textbf{Evaluation Metrics.}
We adopt 1PE and 2PE (the percentage of pixels with disparity error $>1$ and $>2$ \rev{pixels}), along with mean absolute error (MAE) and root mean squared error (RMSE) of disparity \rev{(both in pixels)}, to evaluate depth/disparity \mbox{estimation on the \rev{held-out DSEC split}.}

\noindent \textbf{Baselines.}
\rev{Table~\ref{tab:sota_comparison_final} compares ELF-Net with representative depth-estimation methods across \mbox{five modality configurations:}}

\noindent $(i)$ \textbf{EV Only Methods:} E2Depth~\cite{hidalgo2020learning} estimates depth from monocular event streams. We label it E-depth in the efficiency plots.

\noindent $(ii)$ \textbf{RGB Only Methods:} We include Depth Anything v2 \cite{yang2024depth}, which estimates depth from monocular RGB frames.

\noindent $(iii)$ \textbf{EV+RGB Fusion Methods:} We compare against RAMNet \cite{RAL21Gehrig}, which fuses RGB frames and event data.

\noindent $(iv)$ \textbf{RGB+LiDAR Methods:} We select DMD3C~\cite{liang2025distilling}, a strong RGB guided depth estimation network.

\noindent $(v)$ \textbf{Event-LiDAR Fusion Methods:} This is our primary comparison category. We select ALED~\cite{Brebion2023LearningTE} and DELTA~\cite{Brebion2025DELTADD}, which are representative methods designed specifically for event and sparse point cloud fusion.
All baselines are evaluated on the same \rev{author-defined held-out} DSEC split and sparse LiDAR setting; when official checkpoints are unavailable, we reproduce the method following the released configuration and modality inputs.

\subsection{Overall Performance} \label{7.2}

\noindent \textbf{Quantitative Comparison.} As shown in Table~\ref{tab:sota_comparison_final}, ELF-Net \rev{performs best among the evaluated methods on the held-out split, achieving the lowest 1PE (16.68), 2PE (6.66), MAE (0.71), and RMSE (1.59). Relative to DELTA, ELF-Net reduces MAE by 0.16 disparity pixels (18.4\%) overall and 0.25 pixels (23.8\%) at night.}

\noindent \textbf{\rev{Quantitative Real-World Comparison.}} \rev{Figure~\ref{fig:comp} reports scene-level results on self-collected data under normal light, low light, and high-speed motion. Over all valid reference pixels in the three displayed images, ELF-Net obtains disparity MAEs of 0.55, 0.65, and 1.08~px, compared with 0.54, 0.80, and 1.32~px for DMD3C and 0.76, 0.80, and 1.41~px for ALED. Within the marked challenging regions, ELF-Net records 0.57, 0.79, and 1.16~px, compared with 0.72, 1.27, and 1.66~px for DMD3C and 0.61, 0.92, and 1.72~px for ALED. ELF-Net therefore improves on both baselines under low light and high-speed motion while remaining \mbox{comparable to DMD3C under normal light.}}

\noindent \textbf{\rev{DSEC Scene-Level Comparison.}} \rev{Figure~\ref{fig:qualitative_results} compares two scenes from the public DSEC dataset. In low light, ELF-Net obtains a disparity MAE of 0.90~px, compared with 1.76~px for DMD3C and 1.23~px for ALED; in normal light, ELF-Net reaches 0.66~px, compared with 0.67 and 0.84~px, respectively. Relative to ELF-Net without structure guidance, the full model reduces MAE from 1.01 to 0.90~px in low light and \mbox{from 0.72 to 0.66~px in normal light.}}

\begin{figure*}[!t]
\centering
\subfigure[\textbf{Motion Speed}]{
    \centering
    \includegraphics[width=0.31\textwidth]{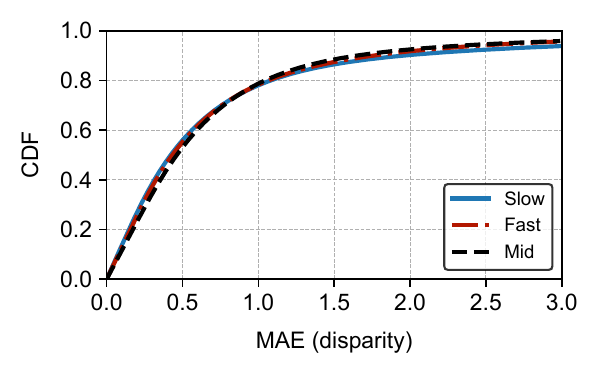}
    \label{fig:robust_speed}
}%
\subfigure[\textbf{Lighting}]{
    \centering
    \includegraphics[width=0.31\textwidth]{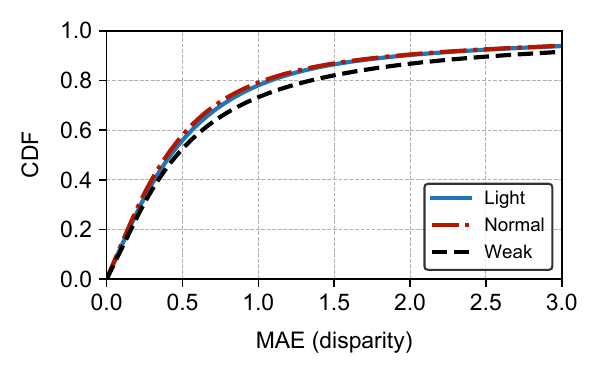}
    \label{fig:robust_lighting}
}%
\subfigure[\textbf{Scene Distance}]{
    \centering
    \includegraphics[width=0.31\textwidth]{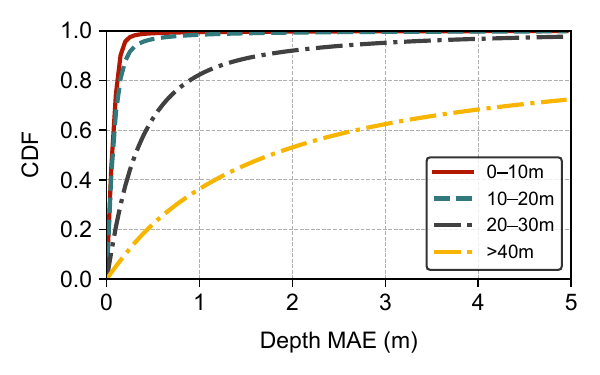}
    \label{fig:robust_distance}
}%
\vspace{0.02cm}
\caption{\rev{DSEC error distributions by operating condition: disparity MAE (px) by (a) motion speed and (b) lighting; (c) depth MAE (m) for the four plotted distance groups: 0--10, 10--20, 20--30, and $>40$~m.}}
\Description{CDF plots with labeled axes and legends: Slow, Mid, and Fast motion; Light, Normal, and Weak illumination; and four reference-distance groups of 0 to 10, 10 to 20, 20 to 30, and above 40 meters.}
\label{fig:robust_test}
\vspace{-0.08cm}
\end{figure*}

\subsection{Ablation Studies} \label{7.3}
\rev{We conduct targeted ablations on two questions: whether motion-aware event encoding improves over a Time Surface baseline, and how structure-guided metric learning changes the result relative to L1-only training. Table~\ref{tab:ablation_study} reports these comparisons. Section~\ref{sec:impact_sparsity} separately examines sensitivity to the Pseudo-LiDAR scan pattern; because the models use matched training and evaluation patterns, that experiment does not isolate an independent pretraining gain.}

\subsubsection{Analysis of Event Representation.}
\rev{Table~\ref{tab:ablation_study} first isolates the motion-aware event channels.}
With the Structure-Guided Metric objective, switching from Time Surface (Row b) to \rev{Motion-Aware} encoding (Row d) improves all metrics, reducing RMSE from 1.7377 to 1.5930 and MAE from 0.7751 to 0.7323; the same trend holds with only L1 loss, where switching from Time Surface (Row a) to \rev{Motion-Aware} encoding (Row c) \mbox{reduces RMSE from 1.8141 to 1.5777.}

\rev{Motion-aware encoding provides the largest measured ablation gain. Because the flow estimator is adopted from E-RAFT, this result supports the representation choice rather than constituting the central contribution of ELF-Net.}

\subsubsection{Analysis of Structure-Guided Metric Learning.}
\rev{We next evaluate} the Structure-Guided Metric objective, which compares predicted and foundation depth after removing local scale and shift.
Comparing Row b with Row a, adding our \rev{structure-guided} objective to the Time Surface model improves all metrics, reducing RMSE from 1.8141 to 1.7377 \mbox{without changing the event encoder.}

\rev{With Motion-Aware encoding, structure guidance reduces MAE by 0.99\% (0.7396 to 0.7323) but increases RMSE from 1.5777 to 1.5930. The current single-run ablation therefore indicates a modest, metric-dependent effect rather than a uniform gain.}

\begin{table}[t]
\centering

\caption{Ablation study on the \rev{held-out DSEC split}. \textnormal{We analyze event representation (Motion-Aware vs. Time Surface) and objective design (Structure-Guided vs. L1-only).}}
\label{tab:ablation_study}
\vspace{-0.08cm}

\setlength{\tabcolsep}{4pt}      %
\renewcommand{\arraystretch}{1.35} %

\resizebox{\columnwidth}{!}{%
\begin{tabular}{ll || cccc} %
\hline \hline
\rowcolor{gray!15}
\textbf{Event Encoding} & \textbf{Loss Function} & \textbf{1PE} $\downarrow$ & \textbf{2PE} $\downarrow$ & \textbf{MAE} $\downarrow$ & \textbf{RMSE} $\downarrow$ \\
\hline \hline

(a) Time Surface & L1 Loss only & 19.7538 & 8.7707 & 0.8344 & 1.8141 \\

\rowcolor{gray!5}
(b) Time Surface & Structure-Guided & 17.9011 & 7.7178 & 0.7751 & 1.7377 \\

(c) Motion-Aware & L1 Loss only & 18.1739 & 7.5256 & 0.7396 & \textbf{1.5777} \\

\rowcolor{gray!5}
(d) \textbf{Motion-Aware} & \textbf{Structure-Guided} & \textbf{17.5674} & \textbf{6.9786} & \textbf{0.7323} & 1.5930 \\
\hline \hline
\end{tabular}
}
\vspace{-0.10cm}
\end{table}

\subsection{\texorpdfstring{\rev{Performance Across Operating Conditions}}{Performance Across Operating Conditions}}  \label{7.4}
\label{sec:robustness_evaluation} %
\rev{We characterize ELF-Net on DSEC across three factors relevant to mobile perception: motion, lighting, and scene distance.}

\subsubsection{Impact of Motion Speed}
\label{sec:impact_speed}
We group the DSEC \rev{held-out sequences} by recorded ego motion into Slow, Mid, and Fast sets. Figure~\ref{fig:robust_speed} presents the \rev{cumulative distribution function (CDF)} of disparity MAE for the three groups.

\rev{The central percentiles are similar across groups: median disparity MAE ranges from 0.4222 to 0.4620, and the 80th percentile ranges from 1.0431 to 1.0812. Mid/Fast 90th-percentile errors (1.6474/1.7572) are also below the Slow-group value (1.9544). Because the groups lack physical speed boundaries and do not form a controlled sweep, we interpret these results as split-specific stability rather than proof of speed invariance.}

\subsubsection{Impact of Lighting Condition}
\label{sec:impact_lighting}
A primary motivation for \rev{using events as the online structural modality} is their high dynamic range (HDR). \rev{The Light and Normal groups exhibit similar median disparity MAE (0.4222 and 0.3991), whereas the Weak group reaches 0.4637. The difference grows in the tail: its 80th/90th-percentile errors are 1.3459/2.5896, compared with 1.0371/1.9160 for Normal. Because the groups lack calibrated illuminance and dynamic-range boundaries, these results characterize the held-out split rather than establish glare invariance; joint night-and-fast-motion and \mbox{flicker conditions remain untested}.}
\subsubsection{Impact of Scene Distance}
\label{sec:impact_distance}
\rev{Figure~\ref{fig:robust_distance} shows depth-error distributions for four reference-distance groups: 0--10, 10--20, 20--30, and $>40$~m. The summary statistics below cover the three groups up to 30~m; the fourth curve extends the comparison \mbox{to more distant scene regions}.}
\rev{Mean absolute errors are 0.0908~m, 0.1356~m, and 0.6696~m for 0--10~m, 10--20~m, and 20--30~m, respectively. Errors increase across these groups, with the lowest mean error \mbox{in the nearest distance range}.}
\rev{The corresponding 95th-percentile errors are 0.1942~m, 0.3581~m, and 2.9227~m in the 0--10~m, 10--20~m, and 20--30~m groups. These depth errors characterize estimation quality but do not by themselves \mbox{define a navigation-safety threshold}.}

\subsubsection{\texorpdfstring{\rev{Sensitivity to the Pseudo-LiDAR Scan Pattern}}{Sensitivity to the Pseudo-LiDAR Scan Pattern}}
\label{sec:impact_sparsity}

\begin{figure}[tp]
    \centering
    \includegraphics[width=0.95\columnwidth]{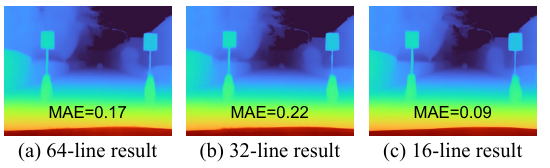}
    \vspace{0.02cm}
\caption{\rev{Qualitative results for the \mbox{\textbf{V-DSEC} scan-pattern sensitivity study.}}}
    \Description{Three qualitative depth predictions compare ELF-Net variants pretrained with simulated 64-line, 32-line, and 16-line Pseudo-LiDAR.}
    \label{fig:vdsec}
    \vspace{-0.08cm}
\end{figure}

\begin{figure*}[t]
\centering
\begin{minipage}{0.31\textwidth}
    \centering
    \includegraphics[width=\linewidth]{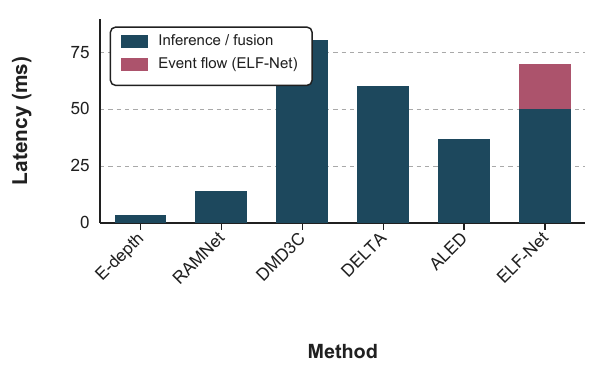}\\[-0.1cm]
    {\small (a) Latency}
\end{minipage}\hfill
\begin{minipage}{0.31\textwidth}
    \centering
    \includegraphics[width=\linewidth]{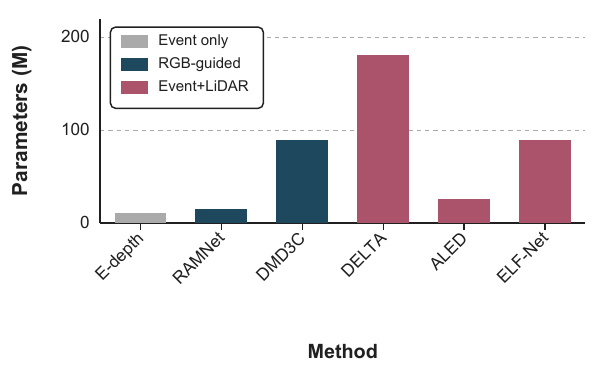}\\[-0.1cm]
    {\small (b) Params}
\end{minipage}\hfill
\begin{minipage}{0.31\textwidth}
    \centering
    \includegraphics[width=\linewidth]{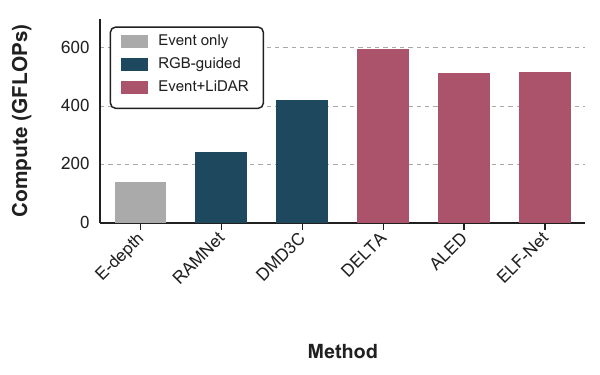}\\[-0.1cm]
    {\small (c) GFLOPs}
\end{minipage}
\caption{\rev{System efficiency study: neural inference latency, model parameters, and GFLOPs. All three panels report the original NVIDIA A6000 benchmark; axes show method versus latency (ms), parameters (M), and compute (GFLOPs), and \mbox{the ELF-Net latency bar stacks event-flow and fusion inference.}}}
\Description{Three bar charts compare latency, parameter count, and floating-point operations for ELF-Net and baseline depth-estimation methods on an NVIDIA A6000.}
\label{fig:efficiency_study}

\end{figure*}

\rev{We examine how the simulated scan pattern used during Pseudo-LiDAR pretraining affects reconstruction on the V-DSEC split.}

\noindent \textbf{Methodology: V-DSEC Transfer.}
We create a synthetic labeled dataset, V-DSEC. Depth Anything v2 ($f_m$) processes DSEC RGB images ($\mathbf{I}_R$) and generates dense pseudo depth maps ($\mathbf{D}_m$) for structural guidance~\cite{yang2024depth}. We then simulate \rev{16-, 32-, and 64-line} Pseudo-LiDAR inputs for pretraining. \rev{This matched-pattern experiment is an internal sensitivity study rather than a public-test result or evidence of held-out generalization.}

We use V-DSEC in the first training stage. We train three separate ELF-Net models, each tasked with reconstructing the dense pseudo depth $\mathbf{D}_m$ while receiving only the synchronized \rev{edge-only} Time Surface and simulated sparse LiDAR.

\begin{table}[H]
\centering
\caption{Performance on the \textbf{V-DSEC} test set for simulated LiDAR sparsities under Pseudo-LiDAR pretraining.}
\label{tab:sparsity_analysis}
\vspace{-0.08cm}

\setlength{\tabcolsep}{4pt}
\renewcommand{\arraystretch}{1.35}
\resizebox{\columnwidth}{!}{%
\begin{tabular}{l || cccc}
\hline \hline
\rowcolor{gray!15}
\textbf{Model (Trained On)} & \textbf{1PE} $\downarrow$ & \textbf{2PE} $\downarrow$ & \textbf{MAE} $\downarrow$ & \textbf{RMSE} $\downarrow$ \\
\hline \hline
ELF-Net (16 Lines) & \textbf{0.7188} & \textbf{0.0787} & \textbf{0.1335} & \textbf{0.1972} \\
\rowcolor{gray!5}
ELF-Net (32 Lines) & 1.9839 & 0.1174 & 0.1956 & 0.2910 \\
ELF-Net (64 Lines) & 1.7175 & 0.1224 & 0.2082 & 0.2904 \\
\hline \hline
\end{tabular}
}
\vspace{-0.12cm}
\end{table}

\noindent \textbf{Results and Analysis.}
Table~\ref{tab:sparsity_analysis} shows that the \rev{matched 16-line configuration} performs best across all metrics (RMSE 0.1972), compared with the 32-line (0.2910) and 64-line (0.2904) \mbox{configurations, as shown in Fig.~\ref{fig:vdsec}.}

\rev{Because the three models change training and evaluation patterns together, the result indicates sensitivity to matched scan geometry rather than an inherent advantage of 16-line input. A common-input control would be required to separate scan-pattern, density, and optimization effects.}
\subsection{System Efficiency Study}
\label{sec:efficiency_study}
\rev{Because ELF-Net targets mobile perception, we separately report the common desktop comparison, the current RTX~5090 neural-path profile, and the scope of the available embedded measurement. We measure neural inference latency, parameters, and GFLOPs for our method and all baselines using a single NVIDIA A6000 GPU for reproducibility.}

\rev{As shown in Fig.~\ref{fig:efficiency_study}(a), the complete neural inference path on the A6000 takes 70.19~ms, comprising 20.00~ms for event-flow estimation with E-RAFT and 50.19~ms for Event--LiDAR fusion. This desktop timing excludes sensor preprocessing and I/O. Although slower than the lightweight ALED (37.11~ms), ELF-Net is faster than the RGB-based DMD3C (80.51~ms) and comparable to DELTA (60.57~ms). The A6000 measurement provides the \mbox{common desktop comparison across methods.}}

\begin{table}[t]
\centering
\caption{\rev{RTX~5090 stage-wise runtime profile of the ELF-Net neural inference path at $640\times480$ \mbox{(batch~1, FP32; 20 warm-up and 100 timed runs).}}}
\label{tab:rtx5090_latency}
\vspace{-0.08cm}
\setlength{\tabcolsep}{2.4pt}
\renewcommand{\arraystretch}{1.15}
{
\resizebox{\columnwidth}{!}{%
\begin{tabular}{lccccc}
\toprule
ELF-Net inference scope & Resolution & Mean & P50 & P95 & FPS \\
\midrule
Event-flow stage (E-RAFT) & $640\times480$ & 15.10 & 15.07 & 15.15 & 66.22 \\
Event--LiDAR fusion stage & $640\times480$ & 37.33 & 37.31 & 37.42 & 26.79 \\
Summed neural path & $640\times480$ & 52.43 & -- & -- & 19.07 \\
\bottomrule
\end{tabular}%
}}
\vspace{0.02cm}
\parbox{\columnwidth}{\footnotesize Latency is reported in milliseconds. The 52.43-ms value is the sequential sum of the two measured stage means, not a separately \mbox{timed sensor-to-output measurement; its FPS is an equivalent rate.}}
\vspace{-0.10cm}
\end{table}

\rev{Table~\ref{tab:rtx5090_latency} profiles the ELF-Net neural inference path on a single desktop RTX~5090; the stage-wise rows describe internal processing stages rather than separate systems. At $640\times480$, event-flow estimation averages 15.10~ms and the subsequent Event--LiDAR fusion stage averages 37.33~ms, giving a summed neural-path latency of 52.43~ms (19.07~FPS-equivalent). The profile excludes one-time initialization, sensor preprocessing, and I/O. The fusion stage reserves 2.04~GiB at peak; E-RAFT uses 375/586~MiB peak allocated/reserved memory, and its cold start takes 149.31~ms. We ported the E-RAFT custom CUDA operators to PyTorch~2.10/CUDA~13 and used the official DSEC checkpoint~\cite{gehrig2021raft} with 12 refinement iterations.}

\rev{An earlier direct port to a Jetson Orin NX (16~GB) runs the Event--LiDAR fusion stage at approximately 300~ms per input at $640\times480$, using the original implementation without TensorRT or ONNX optimization. This fusion-only measurement excludes event-flow estimation and I/O and demonstrates execution of the fusion network on an embedded device. Section~\ref{sec:limitations} discusses the implications for \mbox{deployment and further runtime optimization.}}

We then analyze model complexity. As shown in Fig.~\ref{fig:efficiency_study}(b), our model has 89.87 M parameters, matching DMD3C and using about half the parameters of DELTA (180.92 M).

Finally, Fig.~\ref{fig:efficiency_study}(c) shows that our cost (516.49 GFLOPs) is comparable to ALED (513.59 GFLOPs) and DELTA (595.94 GFLOPs). \rev{The parameter and GFLOP panels characterize the fusion network; E-RAFT, embedded power, and full-system memory are reported separately or remain outside these counts.}

%% file: Discussion.tex
\section{Discussion and Limitations}
\label{sec:limitations}

\rev{ELF-Net transfers dense RGB-foundation geometry into an Event-LiDAR student during training, with only events and sparse LiDAR required at inference. This separates training-time supervision from \mbox{deployment-time sensing and computation.}}

\noindent \textbf{Low event rate scenes.}
Event cameras respond to brightness changes, so their structural advantage weakens when the platform is nearly static, the scene has low texture, or object motion is limited. In such cases, the Time Surface and E-RAFT flow channels become sparse or noisy, and the network relies more heavily on LiDAR propagation. ELF-Net still receives metric anchors from LiDAR, but fine boundaries may be \mbox{less reliable than in high motion or high contrast scenes.}

\noindent \textbf{Calibration and synchronization sensitivity.}
The method assumes accurate LiDAR and event calibration and timestamp alignment. Projection noise, rolling timing offsets, or imperfect motion compensation can move sparse LiDAR anchors across object boundaries, which directly affects both metric supervision and valid depth reinsertion. Our implementation filters invalid projections and keeps the nearest point per pixel. \rev{A controlled timestamp-offset and extrinsic-perturbation \mbox{study is still needed to quantify calibration tolerance.}}

\noindent \textbf{Foundation model dependence during training.}
The depth foundation model generates pseudo depth and structural guidance during training. If the synchronized RGB frame is severely underexposed, overexposed, or blurred, the reliability gate disables the structural loss and those samples receive less dense guidance. Explicit uncertainty estimates could allow the gate to vary the strength of supervision continuously.

\noindent \textbf{\rev{Sensor-suite trade-offs.}}
\rev{Event-LiDAR favors high-temporal-resolution structure and sparse metric range, whereas RGB retains richer texture in benign scenes. RGB also adds bandwidth, calibration, computation, and photometric failure modes. The IMU supports our offline reference but supplies no per-pixel depth; online inertial fusion would require a separate design and evaluation. The selected sensor suite therefore represents a deployment trade-off rather than a universally superior configuration.}

\noindent \textbf{\rev{Real-world evidence and generalization.}}
\rev{Figure~\ref{fig:comp} reports self-collected results under normal light, low light, and high-speed motion; Figure~\ref{fig:qualitative_results} instead uses the public DSEC dataset. Both show scene-level results, not dataset-wide averages. Broader route-level, static-scene, and adverse-weather tests would clarify generalization. Joint nighttime and fast-motion operation, flicker, and downstream control remain open targets; \mbox{depth error alone does not define task-level safety.}}

\noindent \textbf{\rev{Deployment efficiency.}}
\rev{Section~\ref{sec:efficiency_study} demonstrates embedded execution of Event--LiDAR fusion on a Jetson Orin NX: the unoptimized port takes approximately 300~ms at $640\times480$, excluding event-flow estimation and I/O. The separate desktop RTX~5090 profile (Table~\ref{tab:rtx5090_latency}) sums to 52.43~ms (19.07~FPS-equivalent), excluding sensor preprocessing and I/O. More capable platforms such as Jetson AGX Orin or Jetson AGX Thor, operator optimization, and lighter or asynchronous flow could reduce embedded latency. Their benefits require device-specific profiling within power and thermal budgets; full-pipeline real-time and \mbox{closed-loop performance remain to be evaluated.}}

%% file: relatedWork.tex
\section{Related Work}
\subsection{Image Guided Depth Estimation.}
Depth completion recovers dense metric depth from sparse measurements~\cite{khan2022comprehensive}. In our setup, projected 128-line and 16-line LiDAR cover about 10\% and 2\% of image pixels, respectively. Many systems use synchronized RGB images to guide completion~\cite{ma2018sparse,van2019sparse}. CSPN++ learns adaptive kernel sizes and iteration counts for depth refinement~\cite{cheng2020cspn++}. Drawing on bilateral filtering and upsampling~\cite{tomasi1998bilateral,kopf2007joint}, BP-Net conditions early propagation on RGB intensity differences and spatial distance~\cite{tang2024bilateral}. Motion blur and difficult lighting can degrade the RGB cues that guide completion~\cite{gallego2020event,bardow2016simultaneous}. ELF-Net uses events to guide depth \mbox{propagation at inference.}

\subsection{\texorpdfstring{\rev{Event-Based Depth Estimation.}}{Event-Based Depth Estimation.}}

Event cameras have high temporal resolution and dynamic range~\cite{posch2010qvga,rebecq2016evo}. PRE-Mamba addresses rain noise using 4D event point clouds~\newcite{ruan2025premamba}. \textit{Monocular methods} use motion across views~\cite{kim2016real,rebecq2018emvs} or learn depth from a single event stream~\cite{zhu2019unsupervised,zhu2025depth}. Metric scale requires a source of scale information, such as an IMU in event-based visual inertial odometry~\cite{zihao2017event}. \textit{Stereo and multi-camera methods} estimate depth from multiple event streams~\cite{ghosh2024two,zhang2022discrete,ghosh2022multi}. A calibrated baseline supplies scale, and low temporal contrast can still leave too few events to match. Stereo event depth also supports \mbox{continuous-time 3D detection~\cite{kang2025unleashing}.}

\textit{Event-LiDAR fusion} provides metric range even where events are sparse. Bartolomei et al.\ use LiDAR depth hints to guide stereo event matching~\cite{bartolomei2024lidar}. ALED and DELTA use monocular events and LiDAR for dense depth~\cite{Brebion2023LearningTE,Brebion2025DELTADD}. Related event fusion systems address obstacle avoidance~\newcite{ding2025hawkeye}, drone localization with mmWave radar~\newcite{wang2025ultra}, and optical and scene flow~\newcite{guo2026x2fusion}. \rev{ELF-Net uses Time Surfaces~\cite{lagorce2017hots}, E-RAFT~\cite{gehrig2021raft}, and CSPN++-style refinement~\cite{cheng2020cspn++}. Its training pipeline transfers foundation geometry using structural supervision inspired \mbox{by Metric3D~\cite{yin2023metric3d}.}}

\subsection{\texorpdfstring{Vision Foundation \mbox{Models for Mobile Perception.}}{Vision Foundation Models for Mobile Perception.}}
DINOv3 illustrates how vision foundation models can learn dense features for downstream perception~\cite{simeoni2025dinov3}. SwiftMap uses a foundation model in its drone-mapping loop~\cite{swiftmap}, and ARIA accelerates online foundation model inference on mobile processors~\cite{aria}. \rev{DMD3C and Depth Any Event Stream distill foundation depth into RGB-LiDAR and event-only students, respectively~\cite{liang2025distilling,zhu2025depth}. ELF-Net transfers dense foundation geometry to a metric Event-LiDAR student. Sparse LiDAR anchors metric scale and remains an inference input, while ELF-Net uses \mbox{RGB and the foundation model only during training.}}

\noindent \textbf{\rev{Alternative sensors.}} \rev{Related approaches use thermal imaging~\cite{shin2023thermal}, multispectral cameras and LiDAR~\cite{park2022adaptive,kim2024crossmodal}, or time of flight~\cite{xie2023mozart} for depth sensing under challenging conditions. Event cameras offer high-rate temporal contrast under different calibration, \mbox{payload, and power constraints.}}

%% file: Conclusion.tex
\section{Conclusion} \label{sec:conclusion}
\rev{We presented ELF-Net, a two-stage framework whose primary contribution is transferring dense RGB-foundation geometry to an Event-LiDAR depth estimator without requiring RGB at inference. Pseudo-LiDAR pretraining and structure-guided metric adaptation teach sparse-to-dense reconstruction while real LiDAR preserves metric scale. On the held-out DSEC split, ELF-Net achieves 0.71 overall and 0.80 nighttime disparity MAE. In the three self-collected UAV/UGV scenes shown in Fig.~\ref{fig:comp}, it achieves 0.55, 0.65, and 1.08~px disparity MAE under normal light, low light, and high-speed motion. Stage-wise profiling on a desktop RTX~5090 yields a summed neural-path latency of 52.43~ms (19.07~FPS-equivalent) at $640\times480$. These results demonstrate the desktop accuracy--runtime trade-off of foundation-guided Event-LiDAR perception, while real-time embedded and \mbox{task-level evaluation remain future work.}}